%% file: main.tex
\documentclass{article}
\usepackage[preprint]{internvla_a2}   

\usepackage{graphicx}
\usepackage{float}
\usepackage{hyperref}                 
\usepackage{url}
\usepackage[margin=1.25in]{geometry}

\usepackage{mathtools}
\usepackage{amsthm}
\usepackage{wrapfig}
\usepackage{adjustbox}
\usepackage{enumitem}
\usepackage{booktabs}
\usepackage{needspace}
\usepackage[ruled,linesnumbered,noresetcount]{algorithm2e}
\usepackage{csquotes}
\usepackage{array}
\usepackage{tabularx}
\usepackage{makecell}
\usepackage{xspace}
\usepackage{multirow}
\usepackage{subcaption}
\usepackage{microtype}
\usepackage[capitalise,noabbrev]{cleveref}   

\theoremstyle{definition}

\newcommand{\ours}{SageVLA-A2\xspace}

\definecolor{baselinecolor}{HTML}{d6eaf8}

\usepackage{colortbl}

\title{\ours: Zero-Shot Instruction Following with \\ Unified Autoregressive Reasoning}
\author{Physical Intelligence Team, Shanghai AI Laboratory\\
  {\small\normalfont Full author list in \hyperref[sec:contributors]{Contributors} section}}
\date{November 2026}

\begin{document}
\raggedbottom
\setlength{\parskip}{5pt}
\vspace*{-20pt}
\maketitle

\begin{figure}[ht]
    \centering
    \vspace{-24pt}
    \includegraphics[width=0.90\linewidth]{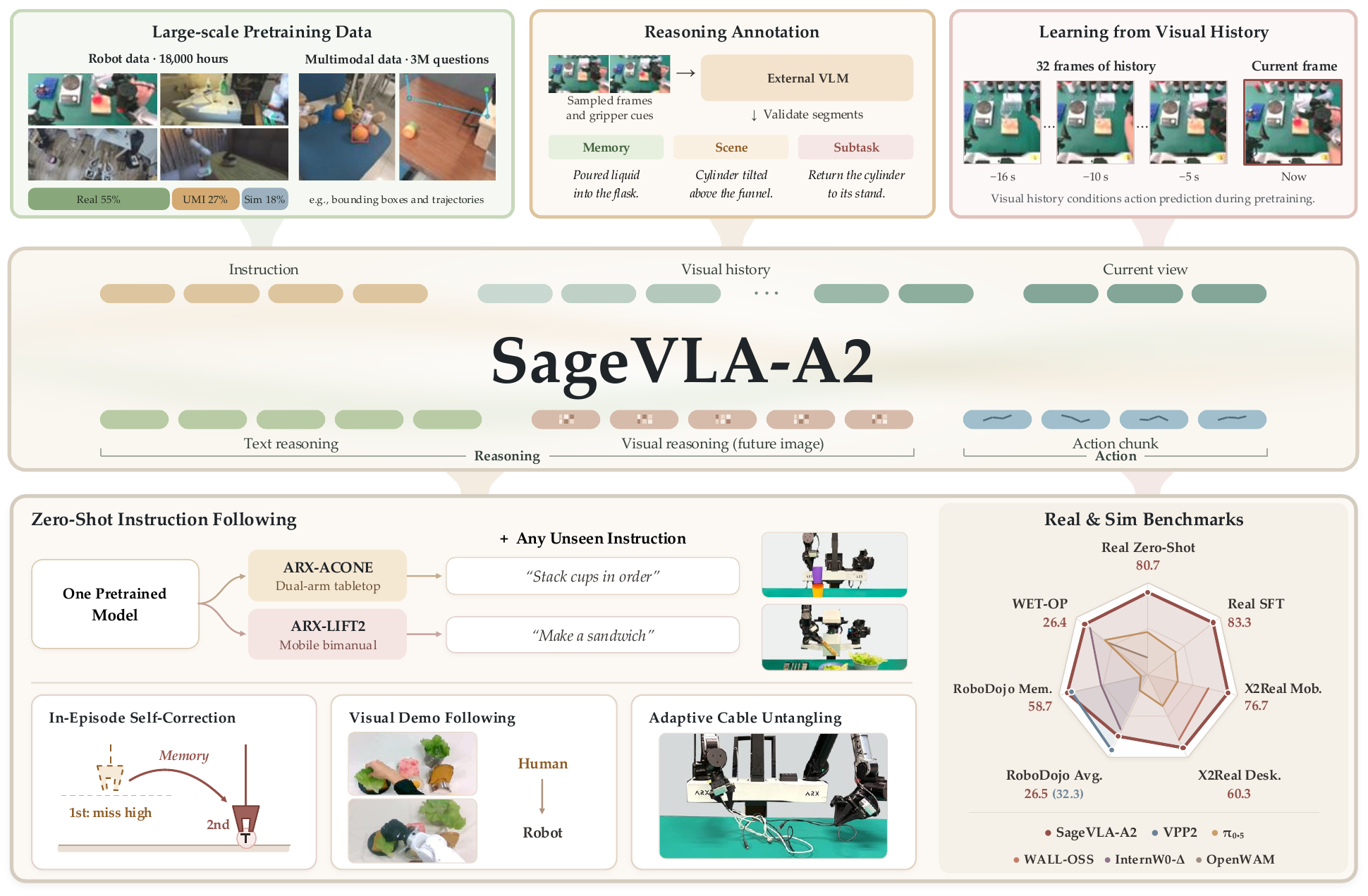}
    \vspace{-1pt}
    \caption{Overview of \ours. Pre-trained with unified autoregressive reasoning over visual history, structured text and visual reasoning, and actions, one checkpoint supports zero-shot instruction following, failure recovery, and fine-tuned transfer.}
    \label{fig:teaser}
\end{figure}

\begin{abstract}
\input{sections/abstract}
\end{abstract}

\input{sections/01_introduction}
\input{sections/02_method}
\input{sections/03_training}
\input{sections/04_data}
\input{sections/05_experiments}
\input{sections/06_conclusion}

\clearpage
\section*{Contributors}
\label{sec:contributors}
\newcommand{\corecontributor}{\textsuperscript{*}}
\newcommand{\corrauthor}{\textsuperscript{\ensuremath{\natural}}}
\newcommand{\projectlead}{\textsuperscript{\ensuremath{\dagger}}}
\newcommand{\contributor}[2]{\mbox{#1#2}}

{Haoxiang Ma\projectlead, Jiahao Jiang\corecontributor, Liqun He\corecontributor, Xiaoxu Xu\corecontributor, Yuxiang Zhou\corecontributor, Ziyan He\corecontributor, Jiafei Cao\corecontributor, Jiaqi Peng, Hangxu Liu, Guosheng Li, Zhaxizhuoma, Hongtao Zhang, Yili Tang, Yunsong Zhou, Yang Tian, Junhao Cai, Yangkun Zhu, Yuan Gao, Xing Gao, Dongzhan Zhou, Ming Zhou, Chunhua Shen, Yao Mu, Weinan Zhang\corrauthor}%
{\renewcommand{\thefootnote}{}%
\footnotetext{\corecontributor\,Core contributor.\quad \projectlead\,Project lead \quad \corrauthor\,Corresponding author.}}

\setlength{\bibsep}{3pt}
\bibliographystyle{abbrvnat}
\bibliography{references}

\end{document}

%% file: sections/abstract.tex
How training data are organized shapes what a model learns.
We introduce \ours, an embodied foundation model centered on unified any-to-any autoregressive reasoning.
Within one autoregressive vision-language backbone, \ours models long visual history, multimodal embodied reasoning, and discrete actions in a shared token space, paired with a lightweight flow-matching decoder for low-latency continuous control.
Conditioned on historical frames, the backbone generates structured text reasoning over completed steps, scene state, and immediate subtasks, while modeling future images and actions in both forward and inverse orders to internalize physical dynamics and goal-directed planning.
Trained on roughly 18,000 hours of robot demonstrations and three million multimodal question-answer pairs, a single checkpoint executes completely new manipulation tasks zero-shot on its pre-training robots, ARX-ACONE and ARX-LIFT2, across mostly unseen objects and randomized placements without task-specific post-training, and uses visual history to recover from failed grasps.
It also adapts via fine-tuning to dexterous embodiments and video demonstrations, and performs well on X2Real, RoboDojo, and WET-OP Bench.
We open-source the pretrained model and code.

\vspace{4pt}
\links{
  \link{homepage}{Homepage}{https://sage-physicalai.github.io/sagevla-a2/},
  \link{code}{Code}{https://github.com/Sage-PhysicalAI/SageVLA-A-series},
  \link{hf}{Model}{https://huggingface.co/collections/InternRobotics/sagevla-a2},
}

%% file: sections/01_introduction.tex
\section{Introduction}
\label{sec:introduction}

Inheriting knowledge from large-scale foundation models, embodied foundation models such as Vision-Language-Action models (VLAs)~\citep{intelligence2024pi0, cai2026internvla, cai2026xiaomi0,team2026xiaomi1} and World Action Models (WAMs)~\citep{cai2026internw0, miao2026internw0delta, ye2026dreamzero, wang2026openwam} have advanced rapidly in recent years.
Despite their architectural differences, these models largely follow the same recipe: pre-training on large-scale robot data, followed by supervised fine-tuning (SFT) on real-robot demonstrations collected for the target embodiment and tasks.
This reliance on task-specific post-training leaves a substantial gap to the ultimate goal of embodied foundation models.
Unlike large language models (LLMs) and vision-language models (VLMs), current embodied models still struggle to follow novel instructions and multi-step task compositions zero-shot without per-task fine-tuning.

While model architectures keep evolving, the way these models learn from embodied data has remained largely unchanged.
Most approaches still cast robot learning as short-horizon imitation: conditioned on an instruction and a few recent observations, the model predicts only the next few actions~\citep{intelligence2025pi05, cai2026internvla, cai2026xiaomi0, team2026xiaomi1, yu2026walloss05technicalreport}.
In contrast to LLMs and VLMs, which learn from long token sequences, each robot training sample spans only a few seconds of context, yet couples far more modalities, including vision, language, proprioception, and action.
As a result, the rich temporal structure of embodied data, such as task progress, physical dynamics, and the consequences of actions, is largely discarded, and the learning signal is confined to the immediate future.
We argue that this paradigm fundamentally limits how much knowledge a model can extract from large-scale embodied data, and in turn its generalization. This bottleneck cannot be overcome by simply scaling up model size or data.

In this paper, we present \ours, an embodied foundation model built around unified any-to-any autoregressive reasoning. Rather than treating action prediction as isolated short-horizon regression, \ours brings robot learning back to the native sequence-modeling paradigm of foundation models, from which zero-shot instruction following and in-episode adaptation emerge as natural capabilities.
Compared with prior methods, its design follows two principles.
First, learning from temporal context is essential. We therefore introduce visual memory from the pre-training stage onward, so that the model conditions on long histories rather than a few recent frames.
Second, actions alone are a single-modality and semantically sparse prediction target. We therefore supervise explicit multimodal embodied reasoning alongside actions: at each decision step, the model generates structured text reasoning covering completed subtask memory, current scene state, and the immediate objective, while also predicting future visual states.

Recent works such as $\pi_{0.7}$~\citep{intelligence2604pi07}, Cosmos3~\citep{agarwal2026cosmos}, and our prior InternVLA-A1/A1.5~\citep{cai2026internvla,ma2026internvla} have shown the benefits of jointly modeling visual history, future states, fine-grained language, and actions.
How to model these heterogeneous modalities together, however, remains an open problem.
Existing designs keep them apart: $\pi_{0.7}$ builds on a VLM and delegates visual prediction to an external generative model, while WAMs such as Cosmos3 assign each modality to a separate expert in a Mixture-of-Transformers.
With modalities split across modules, their training objectives are hard to unify and knowledge is hard to share across them.
Inspired by unified multimodal models that perform understanding and generation within a single model, such as Emu3~\citep{wang2024emu3} and SenseNova~\citep{diao2026sensenova}, and their recent adoption in robotics by Xiaomi-Robotics-U0~\citep{li2026xiaomi}, \ours adopts an any-to-any formulation: structured text reasoning, future images, and discrete actions share one token space within a single autoregressive VLM and are learned jointly through next-token prediction.
Within this unified sequence, future states and actions can be generated in either order: predicting future images before actions supports goal-directed visual planning, whereas predicting actions before future images teaches forward physical dynamics. Mixing both orders during pre-training internalizes planning and dynamics into the VLM's shared representations, improving control even when future-image decoding is bypassed at deployment. While the VLM backbone serves as the core reasoning and control model, we attach a lightweight flow-matching decoder to translate its representations into smooth, low-latency continuous actions on real hardware.

After pre-training on multimodal data and approximately 18,000 hours of robot demonstrations, we deploy the same \ours checkpoint directly on ARX-ACONE and ARX-LIFT2 without any task-specific fine-tuning. Although both robot platforms appear in the multi-task pre-training corpus, most evaluated objects were never seen during training and are at most similar in category, with only a small fraction reused; moreover, all evaluated tasks, natural-language instructions, and randomized scene placements are completely distinct from pre-training.
Across four tasks, \ours substantially outperforms $\pi_{0.5}$ and OpenWAM trained on the exact same robot demonstrations, demonstrating that unified autoregressive pre-training enables a single checkpoint to execute genuinely new tasks where conventional imitation policies fail.
Our ablations further show that pre-training with visual history improves memory-dependent manipulation, bidirectional future-action training strengthens direct action inference without extra test-time latency, and text reasoning substantially benefits multi-step zero-shot tasks while allowing stronger external VLMs to guide the fixed action policy.
We further evaluate in-episode memory adaptation, video demonstration following, and fine-tuned transfer on cable untangling, metal--organic framework (MOF) reaction setup, and dexterous bottle uncapping, complemented by X2Real~\citep{x2real}, RoboDojo~\citep{chen2026robodojo}, and WET-OP Bench.
We release the pretrained model and code and provide a public API for running the policy.

%% file: sections/02_method.tex
\section{Method}
\label{sec:method}

\begin{figure}[htbp]
  \centering
  \includegraphics[width=\linewidth]{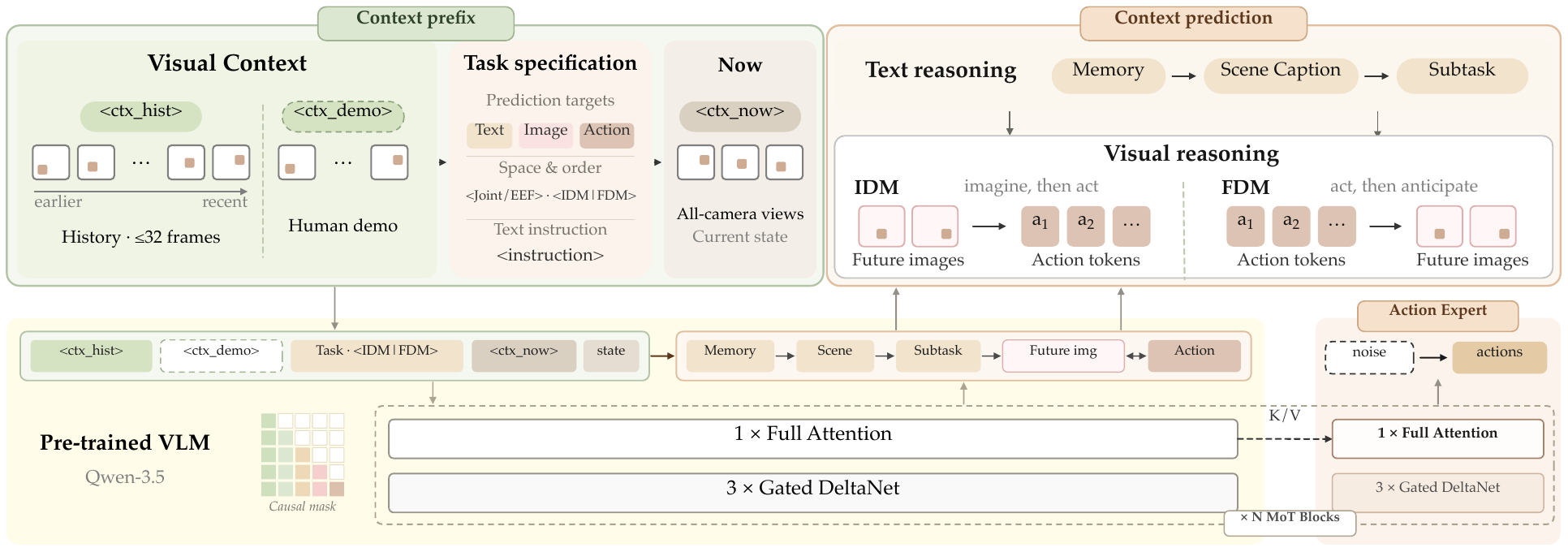}
  \caption{Architecture of \ours. Conditioned on visual context, task specification, and the current observation and state, a pretrained VLM models textual reasoning, future images, and discrete actions within a single token sequence under a causal mask. Text reasoning predicts memory, scene caption, and subtask in order, while visual reasoning supports both future-first IDM and action-first FDM generation orders. A lightweight action expert reads full-attention keys and values to decode continuous actions from noise.}
  \label{fig:arch}
\end{figure}

We construct a \emph{unified embodied sequence} to capture the multimodal and temporal structure of embodied data within a single autoregressive stream.
As shown in \cref{fig:arch}, \ours centers perception, multimodal embodied reasoning, world modeling, and discrete action prediction in a single pretrained VLM backbone, and pairs it with a lightweight flow-matching decoder in a Mixture-of-Transformers (MoT) design.
The autoregressive VLM carries the primary modeling capacity and learns unified task and physical representations, while the lightweight action expert serves as a fast continuous readout for real-time robot control.

\subsection{Embodied Sequence Representation}
\label{sec:sequence_representation}

In conventional imitation learning, a policy predicts an action chunk $\mathbf{a}_t=(a_t,\ldots,a_{t+H-1})$ of horizon $H$ from the current multi-view observation $o_t$, proprioceptive state $q_t$, and language instruction $\ell$.
We extend this formulation with richer context and prediction targets, organized into a unified embodied sequence.
Its context prefix $X_t$ places visual context first, followed by the task specification and then the current observation and state, providing shared conditioning for the predictions that follow.

\paragraph{Visual context.}
Visual context complements the current observation with execution history and optional task demonstrations.
We construct the history $\mathcal{H}_t=(h_{t_1},\ldots,h_{t_N})$ from head-camera frames sampled at a fixed temporal stride during the ongoing execution.
The sampled frames satisfy $t_1<\cdots<t_N<t$ and are arranged chronologically.
We retain up to a maximum number of recent sampled frames to provide temporal evidence of task progress and scene evolution.
An optional human demonstration specifies the task visually through frames sampled uniformly across the recording.
These frames capture the intended manipulation process and outcome.
At inference, the policy can use the demonstration as a visual instruction with its parameters fixed.
Separate source markers distinguish execution history from demonstrations.
Both are encoded through the VLM's native video pipeline with timestamp tokens.
This construction extends the temporal context available for each decision while retaining an $H$-step action prediction horizon.

\paragraph{Task specification and current observation.}
The task specification defines the task to perform, the action space to use, and the outputs to predict.
The language instruction $\ell$ specifies the task.
A control-mode token selects joint-space or end-effector control.
An output list selects the textual fields, future images, and actions to predict.
The current observation $o_t=\{o_t^{(k)}\}_{k=1}^{K}$ contains images from the $K$ camera views available on the embodiment.
These images provide multi-view evidence of the current scene and form a separate block with a current-observation marker.
A learned projection embeds the proprioceptive state $q_t$ as a single state token.

\paragraph{Multimodal tokenization.}
Input images and videos retain the pretrained VLM's visual encoding pipeline.
For image generation, Index Backpropagation Quantization (IBQ)~\citep{shi2025ibq} maps images to discrete codebook indices.
Its pretrained encoder and decoder remain frozen during policy training.
Selected current views provide discrete conditioning tokens, while the corresponding observations at $t+H$ provide future-image targets.
The FAST tokenizer~\citep{pertsch2025fast} maps each continuous action chunk $\mathbf{a}_t$ to a discrete token sequence $A_t$.
Both vocabularies extend the VLM vocabulary and share its embedding table and output projection.
Modality delimiters mark segment boundaries.

\subsection{Unified Autoregressive Embodied Reasoning}
\label{sec:unified_modeling}

To turn a VLM into a generalist embodied reasoner and controller, we formulate \emph{structured text reasoning}, \emph{bidirectional visual-dynamics reasoning}, and \emph{discrete action generation} as one unified next-token prediction problem.
A single backbone $p_\theta$ learns these complementary targets, with each prediction conditioned on the input prefix and preceding generated content.

\paragraph{Text reasoning.}
Acting in a temporally extended task requires understanding past progress, the present scene, and the immediate objective.
We supervise these three steps explicitly as an ordered text segment:
\begin{equation}
  R_t = [M_t;\, C_t;\, S_t],
  \label{eq:text_reasoning}
\end{equation}
where textual memory $M_t$ describes the last completed subtask, scene caption $C_t$ describes the current scene, and subtask $S_t$ specifies the immediate objective.
Generated before visual and action tokens, $R_t$ summarizes long visual history and multi-step instructions into an explicit semantic state that guides downstream visual and action prediction.
Available fields are selected independently and listed in the task specification, with their relative order preserved.
The selected fields form a single text segment, generated from $p_\theta(R_t\mid X_t)$; samples without selected fields omit this segment.

\paragraph{Bidirectional visual-dynamics reasoning.}
Action-only supervision leaves future observations in the same trajectory unused as prediction targets.
Within a unified autoregressive sequence, future visual observations $V_t^{+}$ at $t+H$ and discrete actions $A_t$ can be arranged in two natural orders, capturing two complementary aspects of embodied intelligence.

In the \emph{inverse dynamics ordering (IDM)}, future-image prediction supports goal-directed visual planning: the model first envisions a target visual subgoal and then infers the actions required to achieve it:
\begin{equation}
  p_\theta([V_t^{+};A_t]\mid X_t,R_t)
  = p_\theta(V_t^{+}\mid X_t,R_t)\,
    p_\theta(A_t\mid X_t,R_t,V_t^{+}).
  \label{eq:idm}
\end{equation}
In the \emph{forward dynamics ordering (FDM)}, the model commits to an action sequence first and then predicts its visual consequences, grounding action representations in physical world dynamics:
\begin{equation}
  p_\theta([A_t;V_t^{+}]\mid X_t,R_t)
  = p_\theta(A_t\mid X_t,R_t)\,
    p_\theta(V_t^{+}\mid X_t,R_t,A_t).
  \label{eq:fdm}
\end{equation}
Here, $[\cdot;\cdot]$ denotes ordered concatenation, and conditioning on the selected order is implicit in both equations.
Specifically, a dedicated predict-mode token in the input prompt indicates the requested generation order, and the accompanying output field lists the prediction targets in that order.
The discrete current-image conditioning blocks that precede future-image generation are omitted from the equations for clarity.

Why interleave both orders in one model? Training IDM alone couples action inference to costly test-time image generation, whereas training FDM alone lacks explicit goal-state planning. By mixing both orders under a single next-token objective, the VLM internalizes both inverse subgoal planning and forward consequence prediction into its shared latent representations. As verified in \cref{sec:ablations}, this joint training improves direct action prediction even when future-image generation is skipped at deployment for low-latency control, while still allowing on-demand visual foresight.

\begin{figure}[htbp]
  \centering
  \includegraphics[page=2,width=\linewidth]{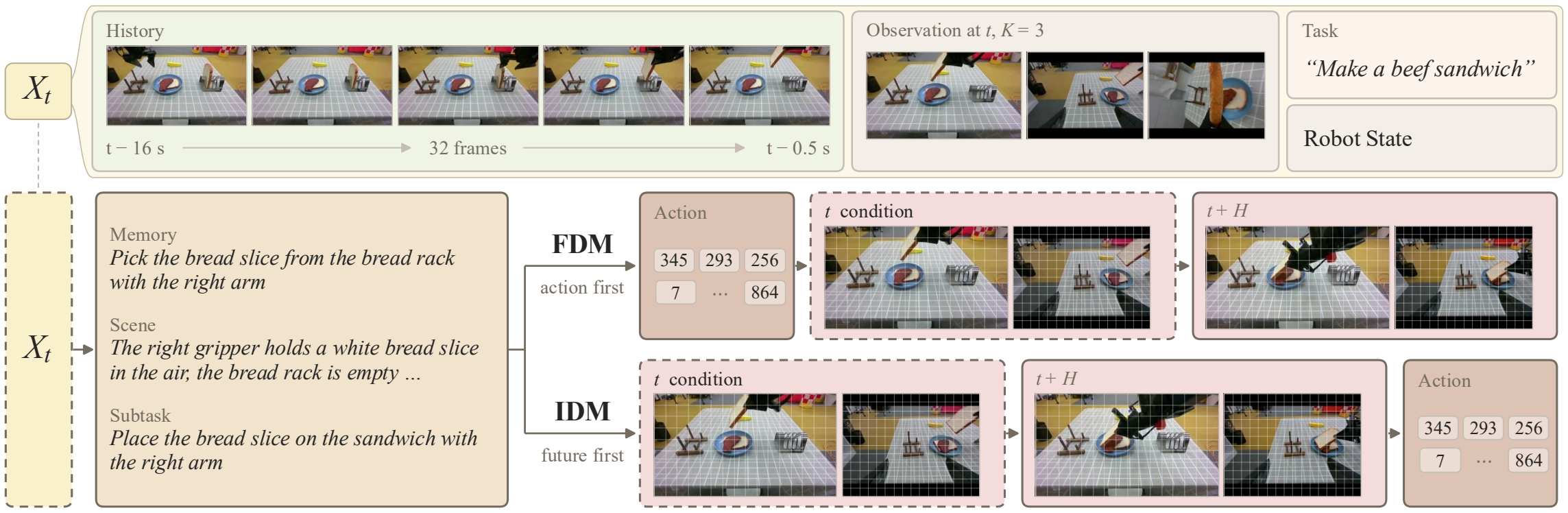}
  \caption{An embodied sequence from a robot demonstration. The upper panel expands the context prefix $X_t$ and the lower shows the same sample in FDM and IDM order.}
  \label{fig:sequence}
\end{figure}

\Cref{fig:sequence} illustrates both orderings for the same robot demonstration.
Memory records the completed retrieval of a bread slice.
The scene caption describes the slice held by the gripper.
The subtask specifies placing it on the sandwich.

\begin{figure}[!t]
  \centering
  \includegraphics[width=0.9\linewidth]{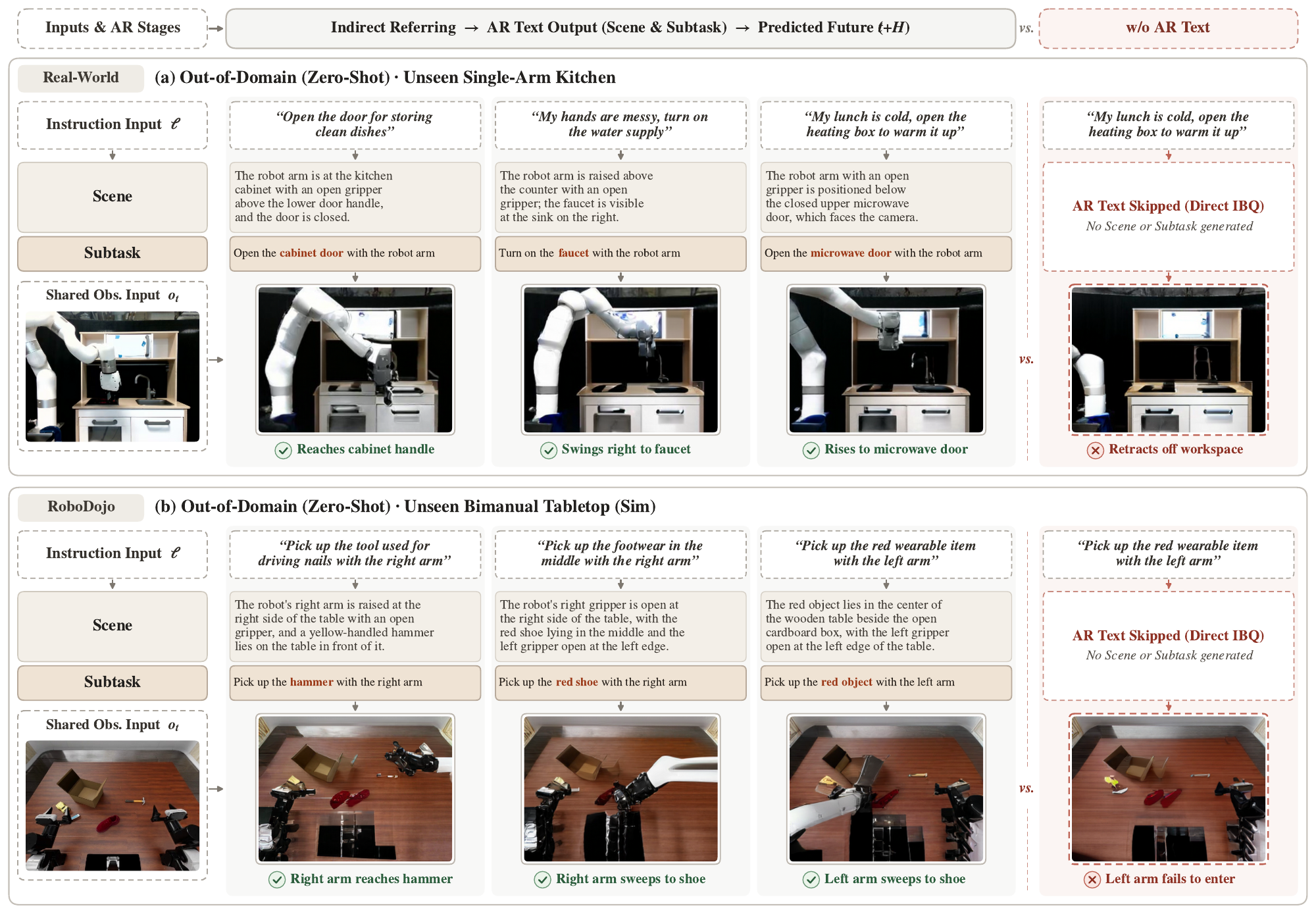}
  \caption{Zero-shot instruction-following reasoning and future-image prediction from a single pretrained \ours model. Starting from the same out-of-domain observation $o_t$ in (a)~an unseen real-world single-arm kitchen and (b)~a simulated bimanual tabletop, distinct indirect referring instructions $\ell$ cause the model to generate target-specific scene and subtask descriptions $R_t$, steering IDM decoding toward diverging goal-directed trajectories at $t+H$. Skipping autoregressive text reasoning (\emph{w/o AR Text}) on the same prompt leads direct IBQ prediction to fail.}
  \label{fig:future_image_vis}
\end{figure}

\Cref{fig:future_image_vis} shows instruction-conditioned zero-shot future observations decoded from $p_\theta(V_t^{+}\mid X_t, R_t)$ by a single pretrained \ours model without task-specific fine-tuning.
Conditioned on the same out-of-domain observation $o_t$ across an unseen real-world single-arm kitchen and a simulated bimanual tabletop, the model first resolves distinct indirect referring instructions $\ell$ into explicit scene and subtask descriptions $R_t$ via $p_\theta(R_t\mid X_t)$, and then decodes diverging, goal-directed future frames at $t+H$.
In contrast, skipping text reasoning and decoding directly from $p_\theta(V_t^{+}\mid X_t)$ fails to ground the implicit referent, showing that $R_t$ actively steers visual foresight within the unified autoregressive stream.

\paragraph{Next-token prediction.}
The VLM predicts all discrete targets with the same output projection.
For each target segment, the softmax is restricted to the corresponding text, IBQ, or FAST vocabulary.
We compute separate losses for robot reasoning text, future images, discrete actions, and VQA answers.
For loss term $m$, let $\mathcal U_m$ be its valid units in the batch and $I_u$ the supervised token positions in unit $u$.
The units are individual future-image views for IBQ and individual samples for the other terms.
Memory, scene caption, and subtask tokens within a sample form a single reasoning text unit.
\begin{equation}
  \mathcal{L}_m
  = -\frac{1}{|\mathcal U_m|}\sum_{u\in\mathcal U_m}
    \frac{1}{|I_u|}\sum_{i\in I_u}
    \log p_{\theta,m}(y_{u,i}\mid X_u,y_{u,<i}),
  \label{eq:ntp}
\end{equation}
where $X_u$ and $y_{u,<i}$ denote the context prefix and preceding tokens of the parent sample.
Conditioning and padding positions are excluded.
Terms without valid targets in a batch are omitted.

\needspace{7\baselineskip}
\subsection{Continuous Action Decoding}
\label{sec:action_expert}

While the VLM backbone can already act directly via discrete FAST tokens, we attach a lightweight flow-matching decoder $v_\phi$ following InternVLA-A1.5~\citep{ma2026internvla} to output smooth, low-latency continuous actions on real robots. Matching the Qwen3.5 backbone~\citep{qwen3.5} at a smaller hidden width, $v_\phi$ reads the visible VLM keys and values $Z_t$ under the mask in \cref{sec:attention_mask} at full-attention layers while processing Gated DeltaNet layers~\citep{yang2025gated} independently. For each robot sample, a single VLM forward pass supplies $Z_t$ across $k$ flow samples $\mathbf{a}_t^{(j)}=(1-\tau_j)\mathbf{a}_t+\tau_j\epsilon_j$ with $\epsilon_j\sim\mathcal{N}(0,I)$ and $\tau_j\in[0,1]$, minimizing the mean squared error $\mathcal{L}_{\mathrm{FM}}$ between $v_\phi(\mathbf{a}_t^{(j)},\tau_j,q_t;Z_t)$ and $\epsilon_j-\mathbf{a}_t$. We optimize the VLM and decoder jointly without knowledge insulation under the overall objective
\begin{equation}
  \mathcal{L}
  = \mathcal{L}_{\mathrm{text}}+\mathcal{L}_{\mathrm{IBQ}}
  +\mathcal{L}_{\mathrm{FAST}}+\mathcal{L}_{\mathrm{VQA}}
  +\lambda_{\mathrm{FM}}\mathcal{L}_{\mathrm{FM}},
  \label{eq:training_loss}
\end{equation}
and integrate Euler steps from $\tau=1$ to $\tau=0$ at inference while reusing $Z_t$.

\subsection{Attention Masking and Inference}
\label{sec:attention_mask}

\begin{figure}[htbp]
  \centering
  \includegraphics[width=\linewidth]{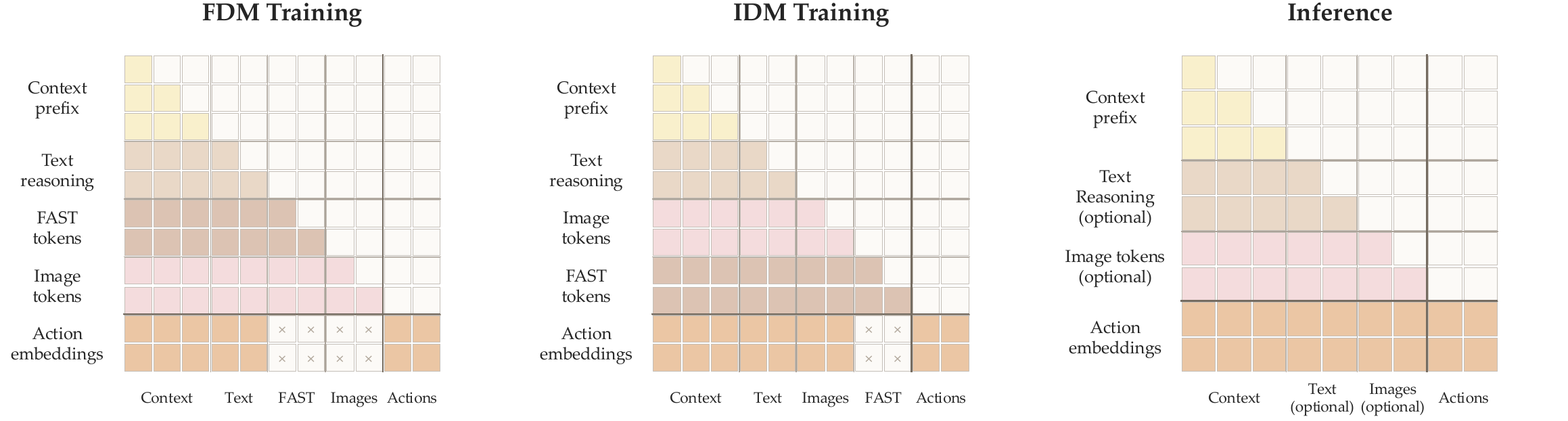}
  \caption{Attention masks for FDM training, IDM training, and inference. Rows are queries; columns are keys and values. Colored cells indicate visible connections, and crosses mark tokens excluded from the action expert. Text and image generation are optional at inference. Only full-attention layers are shown; the expert state token is omitted.}
  \label{fig:attention_mask}
\end{figure}

As shown in \cref{fig:attention_mask}, the VLM uses causal attention throughout the embodied sequence.
The action expert attends to the visible VLM context, its projected state token, and the noisy action chunk, with bidirectional attention within the chunk.
The state token attends only to itself and the visible VLM context.
The expert is restricted to VLM tokens preceding the discrete action-start marker, and its positional indices continue from the last visible token.
This excludes teacher-forced action targets and all subsequent tokens, matching the context available when action decoding begins at inference.

For FDM sequences, the expert sees the input prefix and any textual reasoning, while the discrete actions and subsequent future-image blocks remain masked.
For IDM sequences, the current-image conditioning blocks and future-image predictions precede the action marker and are also visible to the expert.
Training supplies teacher-forced future-image tokens in these positions.
At inference, the VLM first generates any requested text fields and, in future-first mode, future-image tokens before the action expert runs.
By default, real-robot deployment runs in action-first mode without decoding future-image tokens to minimize latency, while enabling text reasoning whenever task-level disambiguation or multi-step tracking is needed.

%% file: sections/03_training.tex
\section{Training Details}
\label{sec:training}

We initialize the backbone from the pretrained Qwen3.5-4B and initialize the action expert at random.
We train both modules jointly in a single stage, including the backbone's visual encoder.
The IBQ tokenizer used for future-image prediction remains frozen.
Robot samples include visual history from the start of pre-training.
We train a single checkpoint for both joint-space and end-effector control using the settings in \cref{tab:training_hyperparameters}.

The learning rate stays constant after warmup.
Each batch mixes robot and multimodal samples according to \cref{sec:sampling_strategy}.
The FDM/IDM ratio applies to robot samples with both action and future-image targets.
We apply the loss weights in \cref{eq:training_loss} after normalizing each term.

\begin{table}[h]
  \centering
  \caption{Pre-training settings.}
  \label{tab:training_hyperparameters}
  \small
  \renewcommand{\arraystretch}{1.12}
  \begin{tabularx}{\linewidth}{@{}Xl@{\hspace{2.4em}}Xl@{}}
    \toprule
    \multicolumn{2}{@{}l}{\textbf{Model}} &
    \multicolumn{2}{@{}l@{}}{\textbf{Optimization}} \\
    \cmidrule(r{1.2em}){1-2}\cmidrule{3-4}
    Backbone & Qwen3.5-4B & Optimizer & Muon \\
    Action expert & 825M & Learning rate & $5\times10^{-5}$ \\
    FDM : IDM & $1{:}1$ & Warmup & 2,000 steps \\
    FM weight $\lambda_{\mathrm{FM}}$ & 10 & Training steps & 260,000 \\
    FM samples $k$ & 4 & Global batch size & 1,600 \\
    \bottomrule
  \end{tabularx}
\end{table}

%% file: sections/04_data.tex
\section{Data Recipe}
\label{sec:data}

Building on our previous work~\citep{ma2026internvla}, we train \ours on robot manipulation data and complementary multimodal data to learn manipulation skills while preserving the VLM backbone’s semantic understanding and spatial grounding capabilities. Compared with InternVLA-A1.5~\citep{ma2026internvla}, we expand the robot corpus with additional real-world demonstrations, introduce a canonical representation of end-effector (EEF) pose actions, and revise the sampling strategy. We first describe the two data corpora and our sampling strategy, then present the canonical EEF representation and our approach to language annotation.

\subsection{Data Corpora}
\label{sec:data_corpora}

\begin{figure}[htbp]
  \centering
  \includegraphics[width=\linewidth]{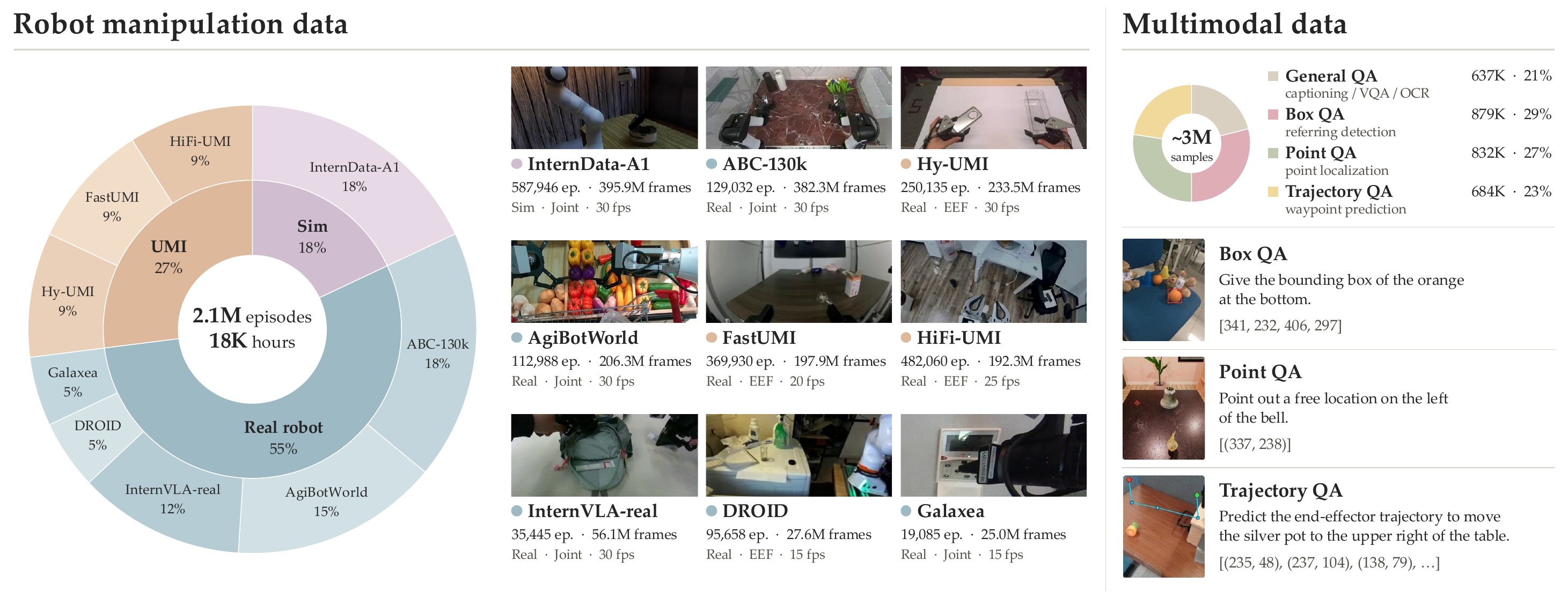}
  \caption{\ours pre-training data.
    The outer ring shows each dataset's share of the robot sampling budget.
    The inner ring groups these shares by collection method (simulation, real robots, and handheld UMI grippers).
    The multimodal panel shows the distribution of QA samples and examples of box, point, and trajectory annotations.}
  \label{fig:pretraining_data}
\end{figure}

Across nine sources, the robot corpus contains 2.1M episodes spanning approximately 18,000 hours and 1.7B frames. We pair these demonstrations with approximately 3M multimodal QA samples for co-training (\cref{fig:pretraining_data}).

\paragraph{Robot Manipulation Data.}
Compared with our previous work, we retain InternData-A1~\citep{tian2025interndataa1} as the synthetic foundation while expanding the real-world corpus to include eight sources (AgiBotWorld~\citep{bu2025agibot_iros}, FastUMI~\citep{zhaxizhuoma2025fastumi}, DROID~\citep{khazatsky2025droidlargescaleinthewildrobot}, Galaxea~\citep{jiang2025galaxeaopenworlddatasetg0}, ABC-130k~\citep{abc2026}, Hy-UMI~\citep{zhang2026hyumi}, HiFi-UMI~\citep{ai2026hifiumilearningdeployablemanipulation}, and InternVLA-real). This expansion adds substantially more handheld demonstration data, providing more extensive coverage of real-world manipulation for pre-training.

All sources are mapped to a shared 32-dimensional action layout, allowing a single action head to learn from both robot trajectories and demonstrations collected with handheld grippers. The layout accommodates both joint-space actions and EEF pose actions, explicitly distinguished by a control-mode tag in the VLM input. Dataset schemas specify the slot mapping for each robot type, with unused dimensions padded with zeros. Joint-space actions encode joint displacements relative to the current state, whereas EEF pose actions encode poses relative to the current EEF frame under a common tool-frame convention, with rotations encoded using a 6D representation (see \cref{sec:eef_representation}). Gripper commands are represented as absolute targets in both action representations and normalized using the corresponding dataset statistics.

Robot episodes provide four complementary forms of supervision. Normalized continuous action chunks are used to construct the flow-matching targets for the action expert, while FAST encodings of the same chunks provide discrete action targets for the VLM backbone. Observations at $t+H$ from selected camera views are encoded online by a frozen IBQ tokenizer to provide future-image prediction targets. We also augment the robot episodes with language annotations for Memory, Scene, and Subtask (see~\cref{sec:lang_anno_pipeline}).

\paragraph{Multimodal Co-training Data.}
We use the same multimodal corpus as InternVLA-A1.5~\citep{ma2026internvla} to help preserve the VLM backbone’s semantic understanding and spatial grounding capabilities during action learning. The corpus comprises four categories, General QA (637K), Box QA (879K), Point QA (832K), and Trajectory QA (684K), covering general vision-language understanding, spatial localization, and end-effector waypoint prediction.

\subsection{Sampling Strategy}
\label{sec:sampling_strategy}

Frame counts in the robot corpus vary by more than an order of magnitude across sources, and the sources use different action representations, including joint-space actions and end-effector (EEF) poses. Sampling in proportion to frame counts across the entire corpus would let the largest sources dominate training and underrepresent smaller sources that contribute a wider range of embodiments and scenes.

We therefore retain a two-level grouped sampling scheme. At the first level, we assign a sampling budget to each source. At the second level, we allocate that budget among its constituent datasets in proportion to $n_i^\gamma$, where $n_i$ is the number of frames in dataset $i$. We set $\gamma=1$, so sampling is proportional to frame counts within each source, while the assigned budgets govern the sampling proportions across sources.

We allocate 55\% of the robot sampling budget to demonstrations collected on real robots, 27\% to handheld UMI demonstrations, and 18\% to simulation (\cref{fig:pretraining_data}). For example, InternVLA-real contributes 3.3\% of the frames and receives 12\% of the robot sampling budget. Across action representations, joint-space and EEF pose actions account for 68\% and 32\% of the budget, respectively.

Finally, we mix robot and multimodal samples at a fixed 7:1 ratio. Each local batch contains exactly seven robot samples and one multimodal sample, with the positions of the two types randomly shuffled. This fixed mixture assigns the robot stream to action and future-image prediction, while the multimodal stream supplies continued language supervision for semantic understanding and spatial grounding.

\subsection{Canonical Representation of End-Effector Pose Actions}
\label{sec:eef_representation}

As shown in \cref{tab:eef_source_conventions},
HiFi-UMI, Hy-UMI, FastUMI, and DROID all provide EEF pose supervision, but differ in rotation representation, EEF frame convention,
gripper direction, and arm ordering.
Moreover, their absolute poses are expressed in different reference frames, making them incompatible for direct use across sources.
Therefore, we introduce a canonical EEF action representation to make these sources compatible for joint training.

We adopt the canonical EEF axes
$(x,y,z)=(\mathrm{F,L,U})$ and the [left, right] arm ordering for bimanual samples.
Before statistical normalization, each arm's action target consists of a relative position, a 6D relative rotation, and an absolute gripper target:
\begin{equation}
    a_{t,k}^{\mathrm{EEF}}
    =
    \left[
        \Delta p_{t,k};\,
        \rho(\Delta R_{t,k});\,
        g_{t+k}
    \right],
    \qquad k=0,\ldots,H-1,
    \label{eq:canonical_eef_action}
\end{equation}
where $\rho(R)$ flattens the first two rows of a rotation matrix into a 6D vector.
This continuous representation avoids quaternion sign ambiguity and Euler-angle discontinuities, while allowing recovery of a rotation matrix through Gram--Schmidt orthogonalization.
The gripper component $g_{t+k}$ specifies the absolute target opening, with larger values indicating a more open gripper.
The resulting action vectors are padded to the shared 32-dimensional layout.
The corresponding state input retains only normalized gripper values, with absolute pose components zeroed out to avoid conditioning on source-dependent reference frames.

\begin{table}[t]
    \centering
    \caption{
        Original conventions of the EEF data sources.
        F, L, U, and D denote forward along the fingers, left, up, and down in the canonical gripper convention, respectively.
        $\uparrow$ open / $\uparrow$ close indicate that
        larger original values correspond to a more open
        or more closed gripper.
    }
    \label{tab:eef_source_conventions}
    \begingroup
    \small
    \setlength{\tabcolsep}{5pt}
    \renewcommand{\arraystretch}{1.3}
    \begin{tabular}{@{}lcccc@{}}
        \toprule
        \textbf{Source}
        & \textbf{Rotation}
        & \textbf{EEF Axes}
        & \textbf{Gripper}
        & \textbf{Arm Order}
        \\
        \midrule
        HiFi-UMI
        & 6D
        & $(x,y,z)=(\mathrm{F,L,U})$
        & $\uparrow$ open
        & [right, left]
        \\
        Hy-UMI
        & Quat.
        & $(x,y,z)=(\mathrm{L,U,F})$
        & $\uparrow$ close
        & [left, right]
        \\
        FastUMI
        & Quat.
        & $(x,y,z)=(\mathrm{F,L,U})$
        & $\uparrow$ open
        & Single / [left, right]
        \\
        DROID
        & Euler
        & $(x,y,z)=(\mathrm{D,L,F})$
        & $\uparrow$ close
        & Single
        \\
        \bottomrule
    \end{tabular}
    \endgroup
\end{table}

To construct the relative pose targets, we first convert the original rotations to the common 6D representation and align their EEF axes.
For source $s$, a fixed rotation $C_s$ gives $\bar{R}=RC_s$, where $R$ is the original EEF orientation and $\bar{R}$ is its canonical counterpart.
Using the current state pose as a fixed reference for the entire action chunk, we express the displacement and orientation of each action target in the current canonical EEF frame.
The displacement is obtained by rotating the position difference into this frame, while the relative orientation is computed by rotation composition rather than elementwise subtraction.
Both quantities are invariant to a common rigid transformation of the world reference frame, removing dependence on its arbitrary position and orientation.
The source-specific conversions, including arm reordering and gripper-direction adjustment, are applied during data loading.
Normalization statistics are computed offline using the same representation transforms, so they reflect the relative pose and absolute gripper targets used for training.
The resulting targets are then normalized before FAST tokenization and action expert training.

\subsection{Language Annotation Pipeline}
\label{sec:lang_anno_pipeline}

\begin{figure}[htbp]
    \centering
    \includegraphics[width=\linewidth]{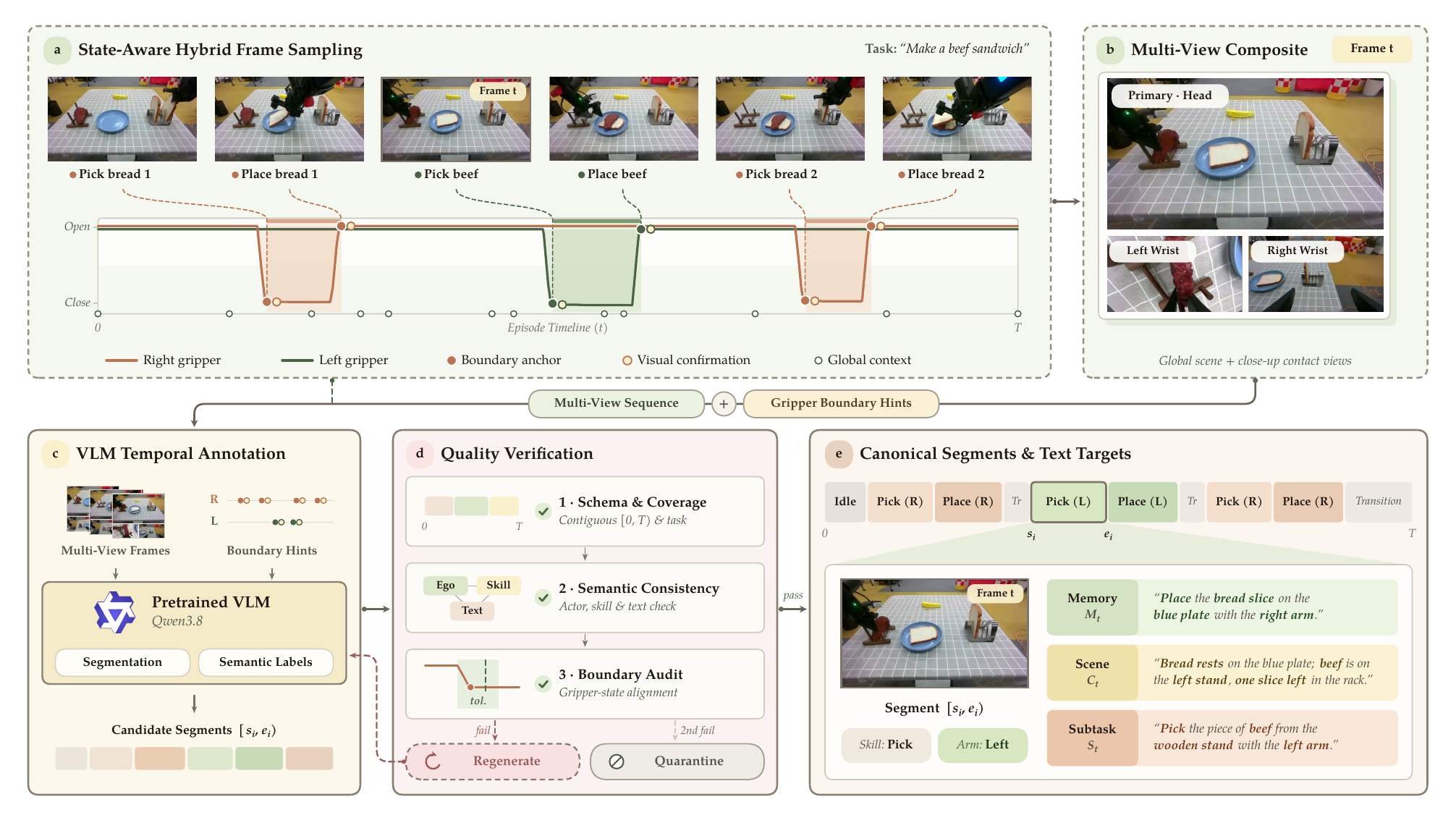}
    \caption{Automated language annotation pipeline. (a)~State-aware hybrid sampling combines stabilized gripper boundary anchors and delayed confirmation frames with uniform context frames. (b)~Synchronized views at each sampled timestamp (e.g., Frame~$t$) are arranged into a multi-view composite. (c)~Given the multi-view sequence and arm-grouped boundary hints, the Vision-Language Model segments the episode into intervals $[s_i, e_i)$ with semantic labels. (d)~Three validation steps assess temporal coverage, semantic consistency, and gripper-boundary alignment, guiding regeneration and episode filtering. (e)~Verified segments populate memory $M_t$, scene caption $C_t$, and subtask $S_t$.}
    \label{fig:annotation_pipeline}
\end{figure}

Learning the text reasoning segment $R_t = [M_t; C_t; S_t]$ in \cref{eq:text_reasoning} requires step-level language supervision aligned with physical execution. Raw robot datasets, however, usually provide at most a single episode-level prompt, omitting intermediate sub-goals, arm assignment, and execution deviations. To annotate millions of episodes across diverse embodiments in \cref{sec:data_corpora}, we build an automated pipeline that grounds task decomposition jointly in synchronized multi-view images and proprioceptive gripper states, as illustrated in \cref{fig:annotation_pipeline}.

\paragraph{State-aware multi-view sampling.}
Key manipulation events such as grasping, releasing, inserting, or handing over an object often happen within a fraction of a second. Uniform subsampling easily misses these brief contacts, whereas dense video exceeds VLM context limits. We therefore combine proprioceptive event detection with an adaptive budget of 12--48 frames per episode scaled by duration and event density (\cref{fig:annotation_pipeline}a). Because raw datasets use different gripper polarities and arm orderings (\cref{sec:eef_representation}, \cref{tab:eef_source_conventions}), we detect open-and-close transitions offline from smoothed gripper speeds without assuming polarity. We place a \textit{boundary anchor} after a detected gripper transition has settled, and include frames captured during arm pauses to cover interactions without gripper movement. Each anchor is paired with a subsequent \textit{visual confirmation} frame, selected before the next same-arm event, to verify the resulting object state, such as lift-off or stable placement. Uniform \textit{global context} frames fill the remaining budget, and the sampler falls back to uniform sampling if state signals are missing or noisy. At each sampled timestamp, up to four synchronized camera views are arranged without cropping into a composite image with the global view on top and wrist views below, adapting to available cameras on single-arm or handheld platforms (\cref{fig:annotation_pipeline}b).

\paragraph{Grounded VLM decomposition and verification.}
Gripper states show \textit{when} contact changes, but only images show \textit{what} is manipulated and whether it succeeds. Feeding raw gripper-state trajectories to the VLM, however, may bias segmentation toward low-level motion patterns rather than task-level semantics. We therefore pass the sampled multi-view sequence, comprising event-related frames (boundary anchors, visual confirmation frames, and arm-pause frames) as well as uniformly sampled global-context frames, to a pretrained VLM (Qwen3.8) for segmentation in a single structured-output pass. The only additional boundary hints are arm-grouped frame-index pairs linking each gripper-state-derived anchor to its subsequent visual confirmation (\cref{fig:annotation_pipeline}c). Using these cues, the model partitions $[0, T)$ into contiguous half-open intervals $[s_i, e_i)$ labeled as \textit{active manipulation}, \textit{transition}, \textit{idle}, \textit{human intervention}, or \textit{unknown}. Each active interval receives one of 18 canonical skills (e.g., \textit{Pick}, \textit{Place}, \textit{Insert}, \textit{Fold}, \textit{Pour}, \textit{Handover}), an initial scene description, an arm-specific subtask, and a brief action caption.

Every prediction then passes three deterministic checks without a separate judge model (\cref{fig:annotation_pipeline}d). (1)~\textit{Schema and coverage} verifies valid formatting, gap-free coverage of $[0, T)$ on sampled frames, and valid pairing between interval types and skills. 
(2)~\textit{Semantic consistency} checks the predicted interval labels, skill assignments, and action descriptions for clear contradictions. Examples include manipulation episodes with no active steps, object transport mislabeled as \textit{idle} or \textit{transition}, human actions attributed to the robot, and grasp-and-lift actions assigned a skill other than \textit{Pick}.
(3)~\textit{Boundary audit} verifies that consecutive \textit{Pick} and \textit{Place} intervals assigned to the same arm align with the corresponding measured gripper closing and opening events, respectively. Each boundary must match its corresponding event within one position in the sampled-frame sequence. The audit flags mismatches without automatically adjusting the predicted boundaries. Failed predictions are regenerated once based on the detected error type. Episodes that still fail schema or semantic validation are excluded from pre-training, while those with only unresolved boundary mismatches retain their verified text annotations with an ambiguity flag.

\paragraph{Supervising embodied text reasoning.}
Verified annotations provide the step-level reasoning targets $R_t = [M_t; C_t; S_t]$ (\cref{sec:unified_modeling}, \cref{fig:annotation_pipeline}e). At each timestep $t \in [s_i, e_i)$, available fields in $R_t$ can be sampled independently during training. Textual memory $M_t$ records the most recently completed active subtask and stays unchanged across \textit{transition} and \textit{idle} intervals, preserving task progress while an arm repositions. Scene caption $C_t$ uses the segment's initial scene description, written as a self-contained present-tense snapshot of object locations, object states, and gripper status without motion verbs. Because segment boundaries align with contact changes, this description remains valid throughout $[s_i, e_i)$ and is compatible with single-frame captioning at inference. Finally, subtask $S_t$ specifies the immediate verb-first objective and active arm. For non-action intervals, it instead provides a brief motion description. These targets guide visual and action prediction.

%% file: sections/05_experiments.tex
\section{Experiments}
\label{sec:experiments}

We design our experiments to test how unified autoregressive pre-training over long visual history and multimodal embodied reasoning translates into downstream robot capabilities.
On two publicly available robot platforms encountered during pre-training, ARX-ACONE and ARX-LIFT2, we deploy a single pretrained \ours checkpoint directly without task-specific fine-tuning to evaluate \textbf{zero-shot instruction following}.

We evaluate \ours in five sets of experiments.
(1)~\emph{Zero-shot instruction following.} We evaluate how well a single pretrained checkpoint executes completely new tasks under randomized placements and mostly unseen objects without task-specific post-training.
(2)~\emph{Transfer through fine-tuning.} We fine-tune the model for real-world tasks, including cable untangling, MOF reaction setup, and bottle uncapping.
(3)~\emph{Using visual context.} We probe two capabilities enabled by pre-training with visual history. After fine-tuning on task demonstrations, we evaluate visual following on demonstrated sandwich recipes and memory-based adaptation using earlier observations from the same episode.
(4)~\emph{Simulation benchmarks.} We measure task performance across established simulation benchmarks.
(5)~\emph{Ablation studies.} We assess the roles of temporal context, discrete future-image modeling, external semantic guidance, and inference latency.

\subsection{Real-World Evaluation}
\label{sec:real_world}

\paragraph{Zero-shot instruction following.}

To avoid ambiguity around zero-shot evaluation in robotics, we explicitly clarify what is seen during pre-training versus what is novel at test time. Both ARX-ACONE and ARX-LIFT2 appear in our multi-task InternVLA-real pre-training subset, which contributes 600 hours across 35,445 demonstrations and receives a 12\% sampling weight in the robot mixture. At evaluation time, however, most test objects were never encountered during training and are at most similar in category, with only a small subset of everyday items reused. Moreover, we perform zero task-specific fine-tuning, and our audit of the pre-training corpus confirms that all evaluated tasks, natural-language instructions, multi-step sequences, and randomized object placements are completely different from pre-training. This protocol tests whether a policy can compose pre-training priors to solve genuinely novel tasks out of the box, rather than replaying familiar trajectories.

\begin{figure}[htbp]
  \centering
  \includegraphics[width=\linewidth]{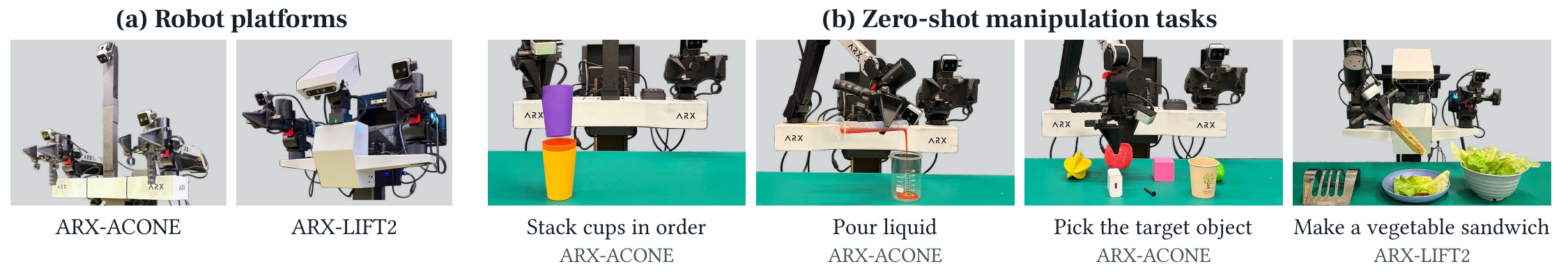}
  \caption{Robot platforms and tasks for zero-shot instruction following.}
  \label{fig:real-robot-overview}
\end{figure}

We evaluate four tasks (\cref{fig:real-robot-overview}). 
In \emph{Pick the target object}, we ask ARX-ACONE to pick each of seven objects across three tabletop arrangements and measure how often it selects the named object. 
In the three multi-step tasks, ARX-ACONE stacks cups in the requested color sequence or pours liquid into a beaker, and ARX-LIFT2 assembles a sandwich. 
To capture partial progress, we report the mean fraction of steps completed over 15 trials per task, varying the initial configuration across trials.

\begin{figure}[htbp]
  \centering
  \includegraphics[width=0.82\linewidth]{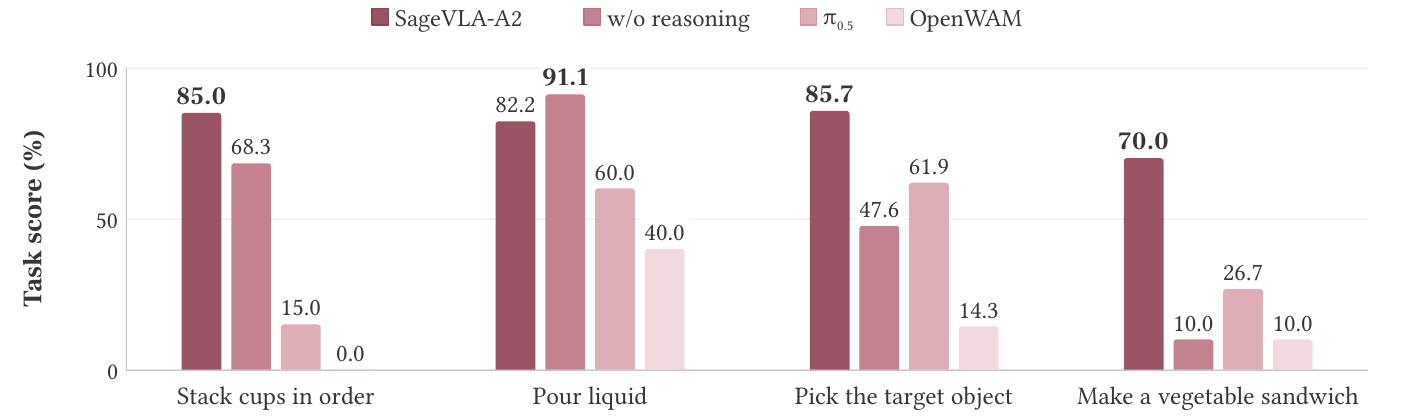}
  \caption{Zero-shot instruction following results. We report picking success rate for instruction-conditioned picking and the mean percentage of steps completed for the three multi-step tasks.}
  \label{fig:zero-shot-score}
\end{figure}

We compare \ours with a vision-language-action model, $\pi_{0.5}$~\citep{intelligence2025pi05}, and a world-action model, OpenWAM~\citep{wang2026openwam}.
To ensure identical exposure to the target robots and objects, we train both baselines for an additional 200,000 steps on the exact same InternVLA-real corpus and evaluate all three checkpoints directly without task-specific SFT.
\Cref{fig:zero-shot-score} shows that \ours outperforms both baselines by a wide margin across all four tasks, confirming that exposure to same-embodiment data alone is insufficient for zero-shot task transfer under short-horizon imitation.
Comparing \ours with and without inference-time text reasoning further illustrates when step-level language helps. Removing text reasoning hurts target picking (85.7\% to 47.6\%), cup stacking (85.0\% to 68.3\%), and especially sandwich assembly (70.0\% to 10.0\%), where scene and memory descriptions help identify targets, track completed steps, and time gripper closure. Conversely, skipping text generation slightly improves pouring (82.2\% to 91.1\%), suggesting that explicit verbal reasoning mainly benefits semantic grounding and multi-step sequencing rather than continuous reactive motion.

\begin{figure}[htbp]
  \centering
  \includegraphics[width=\linewidth]{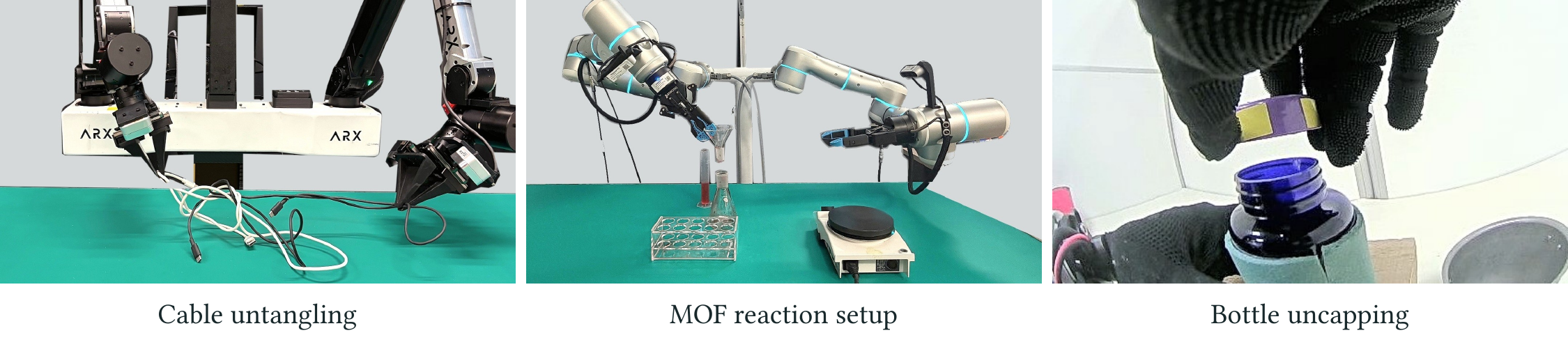}\par
  \includegraphics[width=\linewidth]{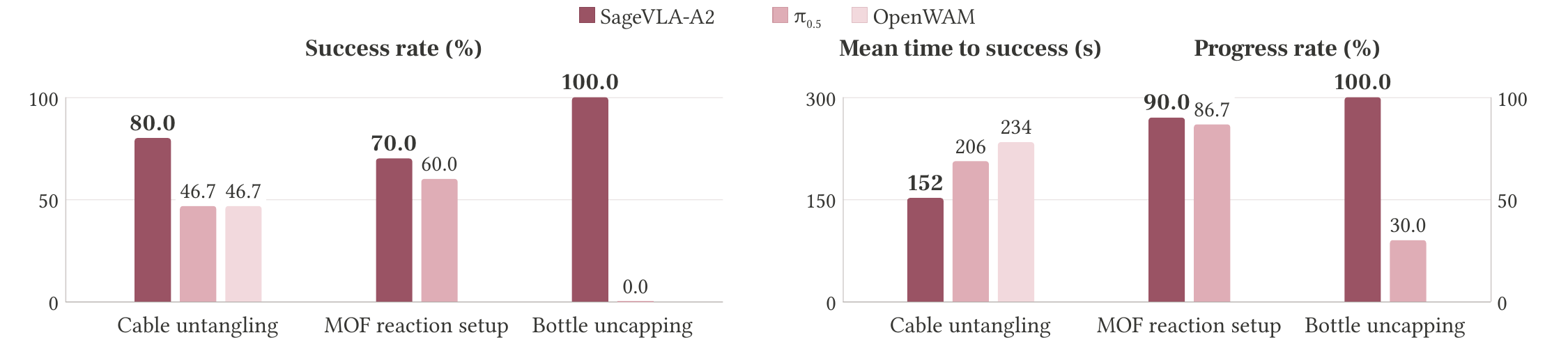}
  \caption{Task-specific fine-tuning on three real-world tasks. Top: real-world evaluation setups for cable untangling, MOF reaction setup, and Wuji bottle uncapping. Bottom: success rates (left), mean completion time for cable untangling, and stage progress rates for MOF reaction setup and bottle uncapping (right).}
  \label{fig:task-specific-ft}
\end{figure}

\paragraph{Task-specific fine-tuning.}
To further evaluate the manipulation capabilities of \ours beyond zero-shot deployment, we fine-tune it on three specialized real-world tasks (\cref{fig:task-specific-ft}): \emph{cable untangling}, long-horizon \emph{MOF reaction setup}, and \emph{bottle uncapping} with a dexterous hand.
Each task targets a distinct challenge.
\emph{Cable untangling} involves highly complex, entangled states where the policy must imitate human-like exploratory attempts and adapt when an attempt fails.
\emph{MOF reaction setup} is a long-horizon laboratory workflow that tests fine-grained state discrimination and manipulation precision across sequential stages.
\emph{Bottle uncapping} on the Wuji dexterous hand evaluates cross-embodiment transfer to a robot morphology completely unseen during pre-training, requiring dexterous, contact-rich control.

As shown in \cref{fig:task-specific-ft}, \ours consistently outperforms the baselines across all three tasks.
The advantage is most evident in \emph{cable untangling}, where \ours achieves a substantially higher success rate (80.0\% vs.~46.7\%) while solving the task markedly faster.
Qualitatively, we observe that when an untangling attempt fails, \ours adapts via targeted corrections to prior failures, rather than random grasp-position changes ($\pi_{0.5}$) or mere repetition (OpenWAM).
On \emph{MOF reaction setup}, \ours similarly leads in both overall completion (70.0\% vs.~60.0\%) and stage progress, reflecting more reliable state tracking and precision across the multi-stage procedure.
Finally, on Wuji \emph{bottle uncapping}, \ours transfers cleanly to the unseen dexterous embodiment and succeeds across all trials, confirming its ability to support fine-grained, contact-rich manipulation beyond its pre-training platforms.

\begin{figure}[htbp]
  \centering
  \includegraphics[width=\linewidth]{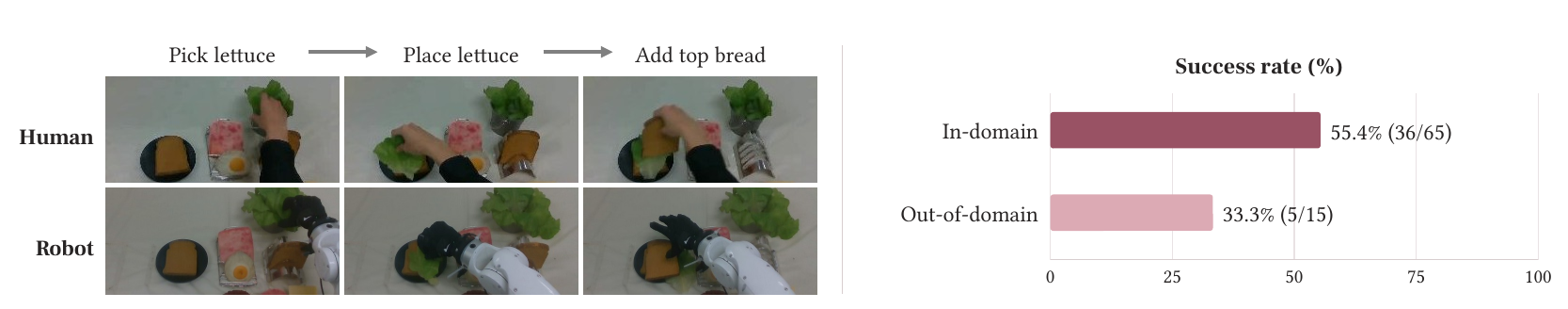}
  \caption{Visual following in sandwich assembly. A trial succeeds when the robot places the fillings in the demonstrated order and adds the top slice of bread.}
  \label{fig:visual-following}
\end{figure}

\paragraph{Visual following.}
We test whether \ours can follow a human demonstration to assemble a sandwich with the Wuji dexterous hand after fine-tuning on paired robot demonstrations. The language instruction stays the same across trials, while the reference video specifies which fillings to use and in what order. As shown in \cref{fig:visual-following}, the fine-tuned policy completes the demonstrated recipe in 36 of 65 trials (55.4\%) on recipes seen during fine-tuning and in 5 of 15 trials (33.3\%) on held-out recipes. All five held-out successes come from the same single-filling recipe, suggesting that following unfamiliar multi-step recipes remains challenging.

\begin{figure}[htbp]
  \centering
  \includegraphics[width=\linewidth]{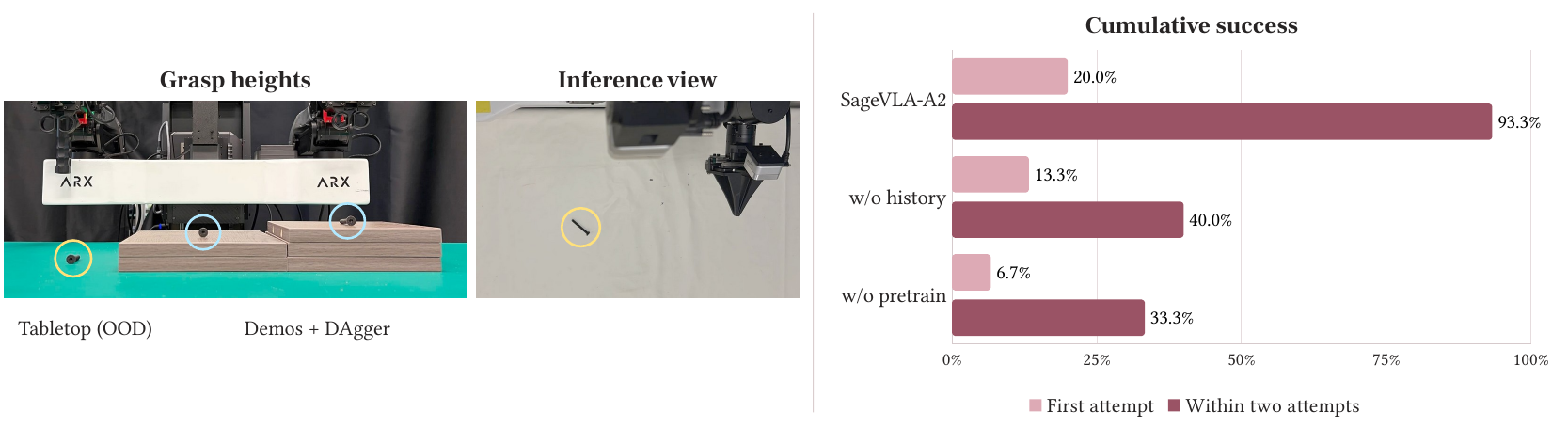}
  \caption{Memory-based adaptation in nail grasping. The bars show cumulative success after one and two grasp attempts at the held-out tabletop height, over 15 trials per policy.}
  \label{fig:memory-adaptation}
\end{figure}

\paragraph{Memory-based adaptation.}
Inspired by MEM~\citep{torne2026mem}, we test whether \ours can use the visual history of a failed grasp to adjust its next attempt. During demonstration collection and DAgger, the nail was placed on raised platforms at two heights. At test time, we placed it directly on the tabletop at a held-out height and covered the surface with a white cloth to reduce visual height cues. As shown in \cref{fig:memory-adaptation}, \ours recovered from 11 of its 12 initial misses on the second attempt. Recovery was less frequent when we omitted historical frames during fine-tuning or trained the same architecture from scratch with history.

\subsection{Simulation Benchmarks}
\label{sec:simulation}

To complement our real-world evaluation, we compare \ours with prior methods on three public simulation benchmarks (X2Real, RoboDojo, and WET-OP Bench). We report results using each benchmark's own evaluation metrics.

\paragraph{X2Real.}
X2Real~\citep{x2real} is a real-to-sim calibrated benchmark that evaluates generalist policies on hierarchical long-horizon tasks across tabletop reasoning, tabletop manipulation, and mobile manipulation. As shown in \cref{tab:x2real}, \ours achieves the highest success rate across all three tracks, with the largest margins in physical manipulation and mobile operation. These results highlight \ours's strength in combining semantic reasoning with precise bimanual and mobile control over extended horizons.

\begin{table}[htbp]
\centering
\caption{Evaluation on X2Real. We report success rate and DAG progress score on the in-distribution split across Desktop Reasoning, Desktop Manipulation, and Mobile tasks.}
\label{tab:x2real}
\small
\begin{tabular*}{\linewidth}{@{\extracolsep{\fill}}lccc@{}}
\toprule
\multirow{2}{*}{Method} & \multicolumn{2}{c}{Desktop (SR/Score)} & \multirow{2}{*}{Mobile (SR/Score)} \\
\cmidrule(lr){2-3}
 & Reasoning & Manipulation & \\
\midrule
Wall-OSS-0.5~\citep{yu2026walloss05technicalreport} & 6.74 / 19.70 & 1.43 / 16.01 & -- \\
DreamZero~\citep{ye2026dreamzero} & 5.44 / 37.88 & 4.26 / 30.54 & -- \\
$\pi_{0.5}$~\citep{intelligence2025pi05} & 34.29 / 53.42 & 17.95 / 38.97 & 29.17 / 52.83 \\
Wall-OSS-preview~\citep{x2robot2026walloss1} & \underline{67.88} / \textbf{79.91} & \underline{39.91} / \underline{54.60} & \underline{58.33} / \underline{77.50} \\
\midrule
\ours & \textbf{68.82} / \underline{77.66} & \textbf{52.33} / \textbf{59.16} & \textbf{76.67} / \textbf{87.67} \\
\bottomrule
\end{tabular*}
\end{table}

\paragraph{RoboDojo.}
RoboDojo~\citep{chen2026robodojo} evaluates bimanual manipulation across 42 simulation tasks covering generalization, precision, long-horizon execution, memory, and open-ended reasoning. As shown in \cref{tab:robodojo}, \ours ranks first in memory across all evaluated policies and agents and places second overall, underscoring the benefit of learning from long visual history during pre-training. At the same time, \ours still trails the larger 14B world-action model VPP2 on visual generalization and fine-grained manipulation, reflecting headroom from scaling up model capacity.

\begin{table}[htbp]
\centering
\caption{Evaluation on RoboDojo. We report success rate and task score across five capability dimensions and their unweighted mean.}
\label{tab:robodojo}
\fontsize{7.2pt}{9.2pt}\selectfont
\setlength{\tabcolsep}{2.4pt}
\renewcommand{\arraystretch}{1.12}
\begin{tabular*}{\linewidth}{@{\extracolsep{\fill}}lcccccc@{}}
\toprule
Method & Generalization & Precision & Long horizon & Memory & Open & Mean \\
\midrule
\multicolumn{7}{@{}l}{\textit{Robot policies}} \\
$\pi_{0.5}$~\citep{intelligence2025pi05} & 8.17 / 13.38 & 5.50 / 12.40 & 14.67 / 23.54 & 4.67 / 5.89 & 1.67 / 1.98 & 6.93 / 11.44 \\
InternVLA-A1.5~\citep{ma2026internvla} & 6.84 / 10.36 & 10.17 / 15.23 & 13.75 / 23.80 & 3.56 / 4.93 & 1.42 / 1.43 & 7.14 / 11.15 \\
Xiaomi-Robotics-1~\citep{team2026xiaomi1} & 17.00 / 23.55 & 18.83 / 26.69 & 23.67 / 38.39 & 6.56 / 7.81 & 3.58 / 3.94 & 13.93 / 20.07 \\
GalaxeaVLA (G0.5)~\citep{liu2026g05} & 12.83 / 18.46 & 20.42 / 28.25 & 32.25 / 44.12 & 7.33 / 8.61 & 1.58 / 1.73 & 14.88 / 20.23 \\
Liber-0~\citep{liberai2026liber0} & 18.61 / 24.99 & \underline{33.17} / \underline{38.28} & \underline{33.17} / 45.98 & 37.33 / 37.77 & 5.33 / 6.68 & 25.52 / 30.74 \\
InternW0-$\Delta$~\citep{miao2026internw0delta} & 22.78 / 30.09 & 23.25 / 31.98 & 29.33 / \underline{46.29} & 34.00 / 34.67 & \underline{10.17} / \underline{10.84} & 23.91 / 30.77 \\
VPP2~\citep{guo2026videopredictionpolicy2} & \underline{29.50} / \textbf{36.39} & \textbf{35.17} / \textbf{43.03} & \textbf{37.00} / \textbf{56.28} & \underline{55.56} / \underline{56.01} & 4.08 / 4.61 & \textbf{32.26} / \textbf{39.26} \\
\midrule
\multicolumn{7}{@{}l}{\textit{Agents}} \\
GPT-6 Astra~\citep{zhang2026unexpected} & \textbf{30.50} / \underline{33.36} & 4.00 / 12.65 & 8.25 / 21.45 & 38.67 / 43.04 & \textbf{31.00} / \textbf{34.36} & 22.48 / 28.97 \\
\midrule
\ours & 20.78 / 27.94 & 27.42 / 34.27 & 23.75 / 37.78 & \textbf{58.67} / \textbf{58.99} & 2.00 / 2.57 & \underline{26.52} / \underline{32.31} \\
\bottomrule
\end{tabular*}
\end{table}

\paragraph{WET-OP Bench.}
WET-OP Bench\footnote{\url{https://sage-physicalai.github.io/Wet-OP-Bench-doc/}} evaluates dual-arm manipulation in scientific wet-lab workflows, verifying task success directly against physical experimental outcomes and serving as a key testbed for physical AI in laboratory science. As shown in \cref{tab:wet_op_bench}, \ours outperforms all baselines on both demonstrated and held-out tasks. In particular, on the zero-shot split where other models rarely complete novel protocols, \ours delivers a clear advantage in both success rate and stage progress, demonstrating its ability to compose learned skills for unseen experimental procedures.

\begin{table}[htbp]
\centering
\caption{Evaluation on WET-OP Bench. We report success rate and stage-wise progress score across 14 demonstrated tasks, 6 held-out zero-shot tasks, and all 20 tasks.}
\label{tab:wet_op_bench}
\small
\begin{tabular*}{\linewidth}{
  @{\extracolsep{\fill}}
  >{\raggedright\arraybackslash}p{45mm}
  >{\centering\arraybackslash}p{26mm}
  *{2}{>{\centering\arraybackslash}p{20mm}}
  @{}
}
\toprule
Method & Demonstrated (14) & Zero-shot (6) & All tasks (20) \\
\midrule
$\pi_{0.5}$~\citep{intelligence2025pi05} & 25.2 / 51.1 & 0.0 / 13.7 & 17.7 / 39.9 \\
OpenWAM~\citep{wang2026openwam} & 23.4 / 55.9 & 0.3 / 12.7 & 16.5 / 42.9 \\
InternW0-$\Delta$~\citep{miao2026internw0delta} & \underline{34.2} / \underline{60.7} & \underline{0.8} / \underline{15.5} & \underline{24.2} / \underline{47.1} \\
\midrule
\ours & \textbf{36.6} / \textbf{66.6} & \textbf{2.5} / \textbf{22.8} & \textbf{26.4} / \textbf{53.5} \\
\bottomrule
\end{tabular*}
\end{table}

\subsection{Ablation Studies and Analysis}
\label{sec:ablations}

\paragraph{Temporal context during pre-training.}
To isolate the effect of visual history during pre-training, we train two variants of \ours with a 2B VLM backbone on the same subset of our data. One sees only the current frame during pre-training, while the other also sees earlier frames. Both receive the same visual history during RMBench~\citep{chen2026rmbench} fine-tuning and evaluation. The variant pretrained with history achieves higher mean success (\cref{tab:rmbench_history}), suggesting that learning to use earlier observations during pre-training helps on downstream tasks that require memory. Our simulation and real-world results also show that a policy pretrained with history performs well on general manipulation tasks.

\begin{table}[htbp]
\centering
\caption{RMBench success rates (\%). We report the mean across ten equally weighted task settings and the two largest task-level gains in the 2B ablation.}
\label{tab:rmbench_history}
\small
\begin{tabular}{@{}lccc@{}}
\toprule
Pre-training Setting & Mean & Place Block on Mat & Put Back Block \\
\midrule
2B, current frame only & 47.69 & 37 & 47 \\
2B, current frame + history & \textbf{64.70} & \textbf{96} & \textbf{99} \\
\midrule
4B, full pre-training (reference) & 86.70 & 100 & 100 \\
\bottomrule
\end{tabular}
\end{table}

\paragraph{Learning from discrete future-image targets.}
Early in our model design, we built a native discrete policy directly on Qwen3.5-2B without an action expert to isolate the impact of discrete future-image generation on action learning in RoboTwin. As shown in \cref{tab:future_image_ablation}, this standalone autoregressive VLM already achieves strong manipulation performance without an action expert, and supervising future-image prediction consistently outperforms action-only training. Notably, joint FDM + IDM training yields the best overall results even under direct action-first inference where no image tokens are decoded at test time (84.12\% vs.~76.44\% baseline and 80.32\% FDM-only), indicating that interleaving both orders strengthens internal dynamics and planning representations during training. At inference time, image-first IDM decoding slightly edges out direct decoding on randomized scenes, but introduces substantially higher latency from generating discrete image tokens. Balancing accuracy and deployment speed, our final model retains mixed FDM + IDM training while defaulting to direct FDM-style inference, preserving the future-image generation capability shown in \cref{fig:future_image_vis}.

\begin{table}[htbp]
\centering
\caption{Ablation on discrete future-image generation on RoboTwin. All variants use a native discrete Qwen3.5-2B model without an action expert; the last two rows evaluate the same checkpoint under direct and image-first inference.}
\label{tab:future_image_ablation}
\small
\begin{tabular}{@{}llrr@{}}
\toprule
Training mode & Inference mode & RoboTwin-Clean & RoboTwin-Random \\
\midrule
Baseline & Direct & 76.44 & 75.75 \\
FDM only & Direct & 80.32 & 79.79 \\
IDM only & Image $\to$ action & 81.92 & 82.66 \\
\midrule
\multirow{2}{*}{FDM + IDM} & Direct & \textbf{84.12} & 82.44 \\
 & Image $\to$ action & 84.10 & \textbf{83.82} \\
\bottomrule
\end{tabular}
\end{table}

\begin{figure}[htbp]
  \centering
  \includegraphics[width=0.94\linewidth]{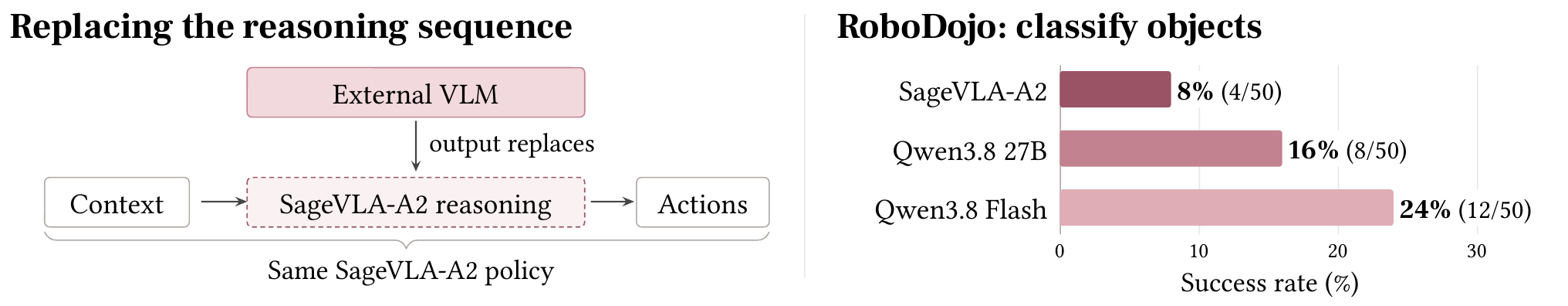}
  \caption{RoboDojo object classification with the same \ours action policy and three sources of text reasoning.}
  \label{fig:external_guidance}
\end{figure}

\paragraph{External semantic guidance.}
Although \ours draws on visual history and language, its ability to interpret a scene and reason about what to do next is limited by its 4B VLM backbone.
Because the action policy receives this guidance as text, a more capable multimodal model can supply the reasoning sequence in its place.
We test this idea by replacing the policy's own reasoning with guidance from Qwen3.8-27B or Qwen3.8-Flash (125B), while keeping action decoding unchanged.
On RoboDojo's \texttt{classify\_objects} task, success rises from 8\% with internal reasoning to 16\% with the 27B model and 24\% with Flash (\cref{fig:external_guidance}).
These gains indicate that downstream action execution actively uses the generated reasoning stream rather than treating text supervision purely as an auxiliary pre-training signal, allowing stronger external VLMs to improve execution without modifying the action policy.

\begin{figure}[htbp]
  \centering
  \includegraphics[width=0.90\linewidth]{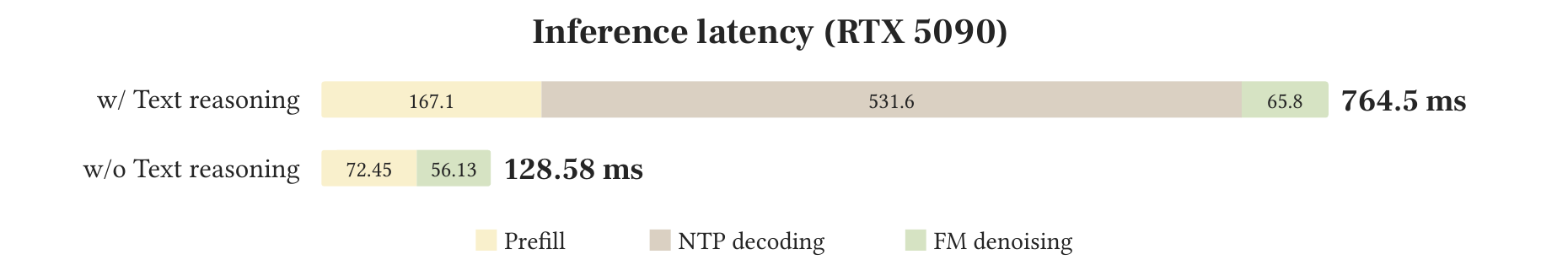}
  \caption{Latency per action chunk on an RTX 5090 with and without text reasoning.}
  \label{fig:inference_latency}
\end{figure}

\paragraph{Inference efficiency.}
We evaluate \ours on a single RTX 5090 in two inference modes: with and without text reasoning (\cref{fig:inference_latency}). When reasoning is enabled, generating reasoning tokens accounts for about 70\% of the time needed to produce an action chunk. Skipping text generation lets the policy output actions sooner, reducing latency from 764.5\,ms to 128.6\,ms per chunk.

%% file: sections/06_conclusion.tex
\section{Conclusion}
\label{sec:conclusion}

We presented \ours, an embodied foundation model centered on unified any-to-any autoregressive reasoning over visual history, structured text and visual reasoning, and actions, paired with a lightweight flow-matching decoder for real-time continuous control. Pretrained on large-scale robot and multimodal data, a single checkpoint executes completely new tasks zero-shot on its pre-training robot platforms, adapts within an episode from visual history, and transfers cleanly to specialized tasks via fine-tuning.

\paragraph{Key findings.}
Our core finding is that unifying long-horizon visual memory, structured text reasoning, and bidirectional visual-dynamics modeling inside a single autoregressive VLM extracts far richer task and physical structure than short-horizon action imitation, making real-world zero-shot instruction following and in-episode failure recovery achievable from a single pretrained policy.

\paragraph{Future work.}
Our results point toward native autoregressive VLMs as a unified foundation for both embodied reasoning and low-level control. Moving forward, we aim to predict variable-horizon action sequences directly from the VLM backbone so the model can switch adaptively between explicit step-level reasoning at key subgoal transitions and fast reactive execution, further streamlining the architecture while scaling up model capacity and data.